\documentclass[letterpaper]{article} %
\usepackage[preprint]{aaai2027}  %
\usepackage[hyphens]{url}  %
\usepackage{graphicx} %
\usepackage{natbib}  %
\usepackage{caption} %
\usepackage{listings}  %
\usepackage{algorithm}  %
\usepackage{algorithmic}
\usepackage{amsmath}  %
\usepackage{booktabs}
\usepackage{xcolor}
\usepackage{tikz}
\usetikzlibrary{positioning,arrows.meta,fit,backgrounds}
\title{NoteStradamus: Notes to Predict Closed LLM Behavior}
\author{Anish Kiran Kulkarni, Andy Hsu, Ravikumar Balakrishnan, Prashanth Arun}
\affiliations{Cisco Systems, Inc.\\
\{aniskulk, andhsu, ravikuba, parun\}@cisco.com}

\begin{document}
\maketitle

\begin{abstract}
Language models are often deployed through APIs that do not expose model weights or activations.
To decide where to rely on these models, users need to know which inputs tend to lead to errors.
We study behavior notes: from labeled examples of a target model's answers, a language model writes a
single explanation per subject domain that describes the kinds of questions the target gets wrong. A
plausible-sounding note may still fail to help prediction, so we test whether a note helps a
predictor model identify the target's errors on new questions from that domain, measured by MCC,
Cohen's kappa and F1. We then propose an agent harness in which the writer iteratively refines its
note based on how much its drafts improve prediction on held-out examples. On 17 test domains from
MMLU and MMLU-Pro, single-pass and agent notes from GPT-5.5 improve prediction for all eight targets
we study in kappa and F1, compared with a baseline given the target's error rate and a baseline given the target's
answers to similar questions. Prompt optimization changes mean kappa from 0.179 to 0.181.
The agent's notes reach 0.209. Finally,
we show that a note's improvement over the error-rate baseline can be used as a reward to train a
smaller open-weight writing agent with GRPO. Training Gemma 4 31B raises kappa on the
training target by 0.013 on average over the three training targets, with no detectable
loss on other targets.
\end{abstract}

\section{Introduction}

Using a language model safely and securely requires knowing under what conditions its outputs
should not be trusted. Benchmark accuracy says how often a model is wrong, but not when it will
produce an error. Interpretability methods can help to predict these errors, but the most capable
models are often only accessible through an API which hides the internal information that
many of these methods rely on. A behavior note describes these error patterns in plain language.
Because it is written from a model's inputs and outputs alone, it is a form of black-box
interpretability.

A useful note needs to describe patterns that hold on new questions. For example, when a language
model writes notes on the law questions of the MMLU-Pro benchmark~\citep{wang2024mmlupro}, many notes
blame long bar-exam scenarios for errors, but on new questions this holds for only some of the
target models (Section~\ref{sec:results}). Notes therefore need careful
evaluation.

We develop a method for writing behavior notes that help predict which questions a black-box language
model will get wrong. From labeled examples in one subject domain, a writer model describes cues in
the questions and answer options that signal a higher or lower risk of error. Following work on
simulatability~\citep{hase2020las,malladi2026opex}, we test each note by giving it to a separate
predictor that forecasts whether the target will answer each new question correctly
(Section~\ref{sec:notes}). To write better notes, the writer can also work as an agent that checks
candidate patterns against the labeled examples and tests its drafts on held-out questions before
finishing. We compare this agent with a single-pass writer and with baselines without a written note.

Using a frontier LLM as the writer incurs recurring costs for every target, domain and model release,
and users cannot update its weights. We therefore train an open-weight writer, Gemma 4 31B, as an agent
with GRPO~\citep{shao2024deepseekmath}, using gains in predictive performance as the reward. On test
domains, we compare the trained and untrained agents on each run's training target and on other
targets.

Our contributions are:
\begin{itemize}
  \item a predictive measure of note quality against a baseline that knows the target's error rate;
        on MMLU~\citep{hendrycks2021mmlu,hendrycks2021ethics} and MMLU-Pro~\citep{wang2024mmlupro},
        notes improve the predictor for all eight targets, and case studies show both
        target-specific failures and plausible patterns that do not hold (\S\ref{sec:notes},
        \S\ref{sec:results});
  \item an agent harness in which the writer checks patterns and drafts with tools, raising F1 over
        single-pass notes for all eight targets and kappa for seven (\S\ref{sec:writers},
        \S\ref{sec:results});
  \item GRPO training of an open-weight writer with the measure as its reward, run separately for
        three training targets: each run gains on its own training target, with no detectable
        loss on the others
        (\S\ref{sec:writers}, \S\ref{sec:results}).
\end{itemize}

\begin{figure*}[!t]
\centering
\includegraphics[width=\textwidth]{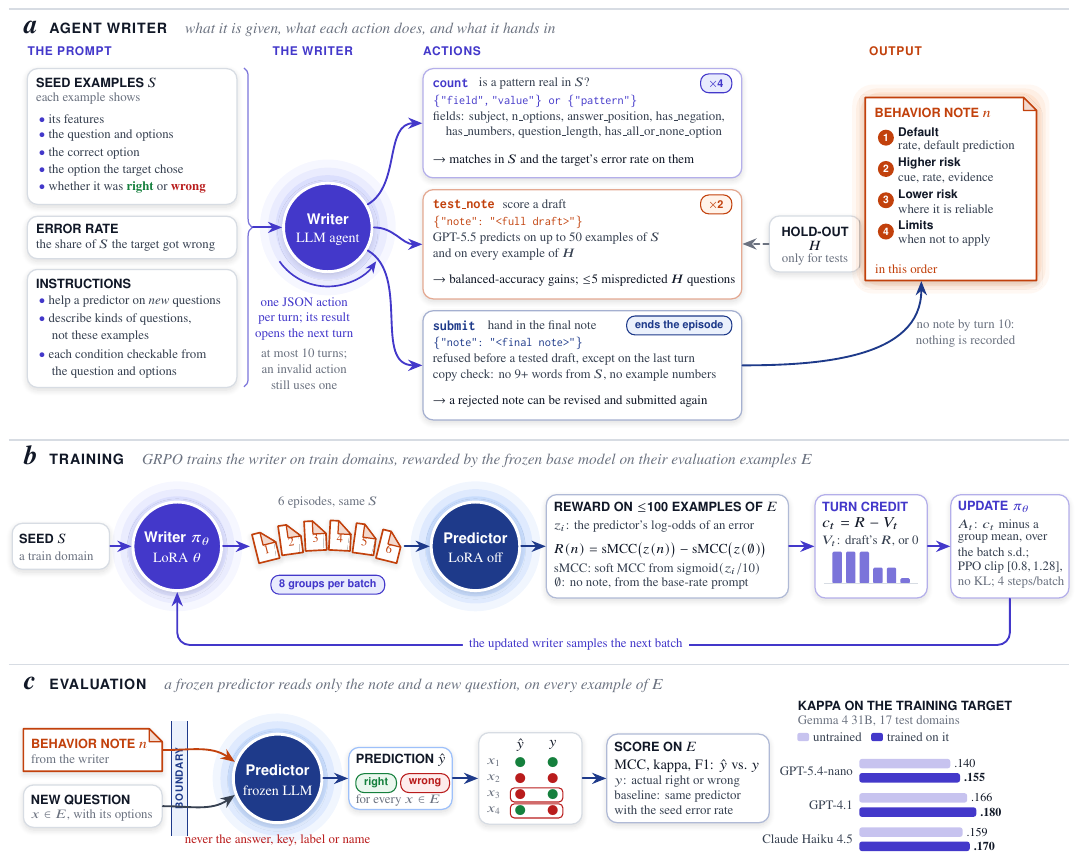}
\caption{Writing, training and evaluating behavior notes. (a)~The agent writer uses \texttt{count}
to check patterns and \texttt{test\_note} to score drafts, revises the draft using the feedback, and
hands in the final note with \texttt{submit}. (b)~During GRPO training, we score notes on a fixed set
of evaluation examples ($E$) from each training domain and give each turn credit for the final note's gain
over the latest draft (Section~\ref{sec:writers}). (c)~The frozen predictor reads the note and one
evaluation question at a time. We score its predictions against the target's actual errors and
compare with the base-rate predictor. The bars show, from Table~\ref{tab:gemma}, each training run's kappa
on its own training target before and after training, with Gemma 4 31B as writer and predictor. The
rows over $E$ and the credits are illustrative.}
\label{fig:overview}
\end{figure*}

\section{Related Work}
\label{sec:related}

\paragraph{Describing model behavior.}
Multiple methods have been introduced to have language models explain other models' behavior. Much
of this work explains one answer at a time, usually by having the model explain its own
answer~\citep{chen2024counterfactual,mayne2026positive}. Other methods describe behavior across many
questions. Report cards~\citep{yang2024reportcards} summarize a model's behavior on a topic,
EvalTree~\citep{zeng2025evaltree} lists the skills on which a model is weak across a benchmark, and
SLED~\citep{malladi2025sled} and VERBA~\citep{doda2025verba} describe where two classifiers disagree.
HypoGeniC~\citep{zhou2024hypogenic} iteratively generates hypotheses that predict a label, keeps or
replaces them according to how well they predict further examples, and returns a list of the
best-performing ones. Our notes are written by an agent that checks its patterns against held-out
examples of the target's answers before submitting, and we train a smaller open model to improve its
capability to serve as a note-writing agent (Section~\ref{sec:writers}).

\paragraph{Evaluating behavioral explanations.}
Behavioral explanations are often evaluated by testing their predictive ability, which is known as
simulatability. \citet{chen2024counterfactual} and
\citet{mayne2026positive} test a model's explanation of one answer by whether it predicts the model's
answers to edited versions of the same question. Prior work also shows that it can be hard to measure
whether an explanation improves prediction, and hard to make it improve prediction at all.
\citet{poche2026limitations} find that a language model acting as the predictor can often produce the
right outputs from its own knowledge of the task, so that explanations change its predictions only
slightly. In
ALMANACS~\citep{mills2023almanacs}, a predictor given the model's answers to the ten most similar
questions did just as well on average as one also given explanations. To account for these
challenges in our work, we test each note on held-out questions its writer never saw. Among our
baselines, we include a predictor given the question but no note, which shows how much the note adds
beyond the predictor's own knowledge. We also include a predictor given the target's answers to
similar questions, as in ALMANACS, which shows whether the note adds more than similar labeled
examples.

\paragraph{Predicting a model's errors.}
Another line of work trains models to directly predict when another model will make errors.
Assessors~\citep{hernandezorallo2022assessors} learn this from the model's past results on other
inputs, and PredictaBoard~\citep{pacchiardi2025predictaboard} provides a benchmark for comparing them.
Generalized correctness models~\citep{xiao2026gcm} extend the idea to a single predictor that works
across many models. While these predictors can produce predictions, the reasoning behind their
predictions is not interpretable.

\paragraph{Training with a prediction reward.}
RLPF~\citep{wu2025rlpf} trains a model to summarize a user's history and rewards each summary by how
well it predicts the user's later actions. OPeX~\citep{malladi2026opex} applies a similar reward to
explanations, using GRPO to train a model that explains a classifier's behavior from about 25 examples
so that a predictor can reproduce its outputs. Our reward is how much a note improves on the
base-rate predictor's agreement with a language model's errors, and we train the writer as an agent
rather than in a single generation pass.

\section{Behavior Notes}
\label{sec:notes}

A behavior note $n$ describes which kinds of questions a target model tends to get wrong in a subject
domain, and how often. Its conditions refer to cues visible in the question and answer options so
that a predictor can apply them to new questions. The method requires only the target's selected
answers, so it works with APIs that withhold the target's weights, activations and log probabilities.

\paragraph{What each model sees.}
We split each domain's questions into seed, hold-out and evaluation examples ($S$, $H$ and $E$). The writer sees seed
questions with their options, answer keys, target choices and correctness labels. An agent also
receives feedback on hold-out questions. We reserve evaluation questions for scoring and withhold
them from the writer. The predictor sees each evaluation question with its options. We withhold
the answer key, target choice and correctness label for that question, and omit the target's name
from the prompt.

\paragraph{Testing a note.}
A frozen predictor decides whether the target will answer each evaluation question correctly
(Figure~\ref{fig:overview}c). Within each comparison, we use the same predictor in the note and
baseline conditions. The note condition adds just the note, which may itself state an error rate.
The base-rate condition supplies the target's seed error rate. A second baseline, adapted from
ALMANACS~\citep{mills2023almanacs}, supplies the ten most similar seed examples with the target's
choices and correctness labels.

We compare predictions with actual errors using the Matthews correlation coefficient
(MCC)~\citep{matthews1975mcc}, Cohen's kappa and F1 for the error class.
Error rates vary widely, so a constant prediction can have high accuracy while getting zero MCC
and kappa. The base-rate comparison measures what the note adds beyond the question and the seed
error rate. The similar-examples comparison tests
whether the note is more useful than labeled examples for this predictor. Section~\ref{sec:writers}
shows how draft checks guide the agent and how evaluation scores from training domains provide a
reward for learning to write notes.

\section{Writing Notes}
\label{sec:writers}

\paragraph{Single pass.}
The writer receives all seed examples, simple question features and the seed error rate, and writes
one note in one reply. The harness rejects a note that copies nine or more consecutive words from a
seed question or refers to a seed example by number. The same copy check applies to agent notes
(Appendix~\ref{app:prompts}).

\paragraph{Optimized prompt.}
For each target separately, GPT-5.5 proposes revisions to the single-pass instructions using earlier prompts, sample notes and
their scores. We rank prompts by how much their notes improve MCC over the base-rate predictor on
up to 100 evaluation questions per training domain. We compare the top two revisions with the
original prompt on validation domains and evaluate the selected prompt on test domains.
Appendix~\ref{app:traintime} gives the search budget.

\paragraph{Agent writer.}
The agent starts from the same seed information and can check a pattern before committing it to a
note. It works in turns, each ending in one action whose result opens the next turn, following
ReAct~\citep{yao2023react}. The \texttt{count} tool reports how many seed questions meet a condition, a feature value or a regular
expression on the question text, and the target's error rate on those questions. The \texttt{test\_note} tool uses GPT-5.5 to predict the
target's correctness on up to 50 seed questions and on the hold-out questions. It reports each
set's gain in balanced accuracy over the base-rate predictor and returns excerpts from up to five
hold-out mistakes, with the correct option letter and the predicted and actual correctness.
The writer can revise its draft using that feedback before submitting it
(Figure~\ref{fig:overview}a and Algorithm~\ref{alg:episode}; its symbols are defined in the
notation paragraph below).

\begin{algorithm}[t]
\caption{One episode of the agent writer}
\label{alg:episode}
\small
\begin{algorithmic}[1]
\REQUIRE writer $\pi$; seed and hold-out examples $S, H$ of one domain, with $e_x = 1$ if the target
  is wrong on $x$; a fixed $S_{50} \subset S$; seed error rate $r = \bar e(S)$; budgets of $K_c = 4$
  counts, $K_n = 2$ draft tests and $T = 10$ turns; token limit $L$
\STATE $m_1 \leftarrow \mathrm{prompt}(S, r)$;\; $k_c, k_n \leftarrow 0$
\FOR{$t = 1$ \TO $T$}
  \STATE $y_t \sim \pi(\cdot \mid m_t)$;\; $a_t \leftarrow \mathrm{action}(y_t)$
  \IF{$a_t = \texttt{count}(\phi)$ and $k_c < K_c$}
    \STATE $o_t \leftarrow \big(|S_\phi|,\ \bar e(S_\phi)\big)$, \;$S_\phi = \{x \in S : \phi(x)\}$;\; $k_c \mathrel{{+}{=}} 1$
  \ELSIF{$a_t = \texttt{test\_note}(n)$ and $k_n < K_n$}
    \STATE $o_t \leftarrow (\Delta\mathrm{BA}(n;S_{50}), \Delta\mathrm{BA}(n;H), M_5(n))$; $k_n \mathrel{{+}{=}} 1$
  \ELSIF{$a_t = \texttt{submit}(n)$ and $(k_n > 0 \lor t = T)$ and $\lnot\,\mathrm{copy}(n, S)$}
    \RETURN $n$
  \ELSE
    \STATE $o_t \leftarrow$ refusal or error, with the reason
  \ENDIF
  \STATE $m_{t+1} \leftarrow m_t \oplus y_t \oplus o_t$
  \STATE \textbf{if} $|m_{t+1}| - |m_1| + \ell > L$ \textbf{then} \textbf{return} $\emptyset$
\ENDFOR
\RETURN $\emptyset$
\end{algorithmic}
\end{algorithm}

\paragraph{Training the agent.}
We train Gemma 4 31B~\citep{gemma2026gemma4} with GRPO~\citep{shao2024deepseekmath} and
LoRA~\citep{hu2022lora} separately on GPT-5.4-nano, GPT-4.1 and Claude Haiku 4.5: targets from three
model families with high error rates (56\%, 38\% and 37\% on the test domains), since a target with
few errors gives little reward signal. GPT-5.5 gives the agent
draft feedback on seed and hold-out questions. For training, frozen Gemma 4 31B, the policy with its
LoRA adapter turned off and the same prompts as the API predictor, scores notes on a fixed set of
evaluation questions per training domain (all of them, or a random 100 if there are more). For
question $q_i$ and note $n$, it reads the log-odds of an error at the first token where the two
possible answers differ,
\begin{equation}
z_i(n) = \log P(\textit{wrong} \mid q_i, n) - \log P(\textit{right} \mid q_i, n),
\label{eq:logodds}
\end{equation}
and $z_i(\emptyset)$ with no note, from the base-rate prompt; in evaluation, it predicts an error when $z_i > 0$.
For training, the hard predictions become probabilities $p_i = \sigma(z_i/\tau)$ with a fixed
temperature $\tau = 10$, and the soft MCC, $\mathrm{sMCC}(z)$, is the MCC~\citep{matthews1975mcc} of
the expected confusion counts under these probabilities~\citep{abhishek2021mccloss}, or 0 when it is
undefined. The reward is
\begin{equation}
R(n)=\mathrm{sMCC}\big(z(n)\big)-\mathrm{sMCC}\big(z(\emptyset)\big).
\label{eq:reward}
\end{equation}
An episode that submits no note receives $R=-0.05$.

Each group of episodes shares the same seed and hold-out split. Let $R$ be the final reward
and $V_t$ the training reward of the latest draft tested before turn $t$, or zero before any draft.
We compute turn credit and normalize it into an advantage, a variant of GRPO's normalized
advantage~\citep{shao2024deepseekmath} that uses the batch's spread instead of the group's:
\begin{align}
c_t &= R-V_t, \label{eq:credit}\\
A_t &= \frac{c_t-b_t}{\sigma_c+10^{-4}}, \label{eq:advantage}
\end{align}
where $\sigma_c$ is the batch standard deviation of turn credits. Before any draft, $b_t$ is
the group's mean final reward. After a draft, it is the group's mean credit over post-draft turns.
Episodes that reach the token limit are left out of $b_t$ and $\sigma_c$ and get $A_t = 0$
(Figure~\ref{fig:overview}b). Each generated token inherits its turn's advantage. Process
supervision in GRPO~\citep{shao2024deepseekmath} also rewards intermediate steps, using a learned
reward model; here the intermediate rewards come from the agent's own tested drafts, scored by the
same predictor as the final note. We maximize PPO's clipped surrogate objective
$\mathcal{J}(\theta)$~\citep{schulman2017ppo} over the $K$ agent tokens of a batch, with DAPO's clip
bounds $[0.8, 1.28]$ and averaging over all tokens~\citep{yu2025dapo}, and with each token weighted by
its truncated importance ratio between trainer and sampler, capped at 3~\citep{yao2025offpolicy}.
We score a checkpoint $s$ by the mean gain in area under the ROC curve (AUC):
\begin{equation}
\overline{\Delta\mathrm{AUC}}_s =
\operatorname{mean}_{n\in\mathcal{N}_s}\!\left[
\mathrm{AUC}\big(z(n)\big)-\mathrm{AUC}\big(z(\emptyset)\big)\right].
\label{eq:auc}
\end{equation}
Here $\mathcal{N}_s$ contains the notes generated in the five batches after step $s$, scored on
their training domains' reward examples. Algorithm~\ref{alg:grpo} selects the highest-scoring
checkpoint, which we compare with the untrained agent on test domains. Appendix~\ref{app:traintime} explains this choice and gives the full settings.

\paragraph{Notation.}
Symbols not defined in the algorithms themselves: in Algorithm~\ref{alg:episode}, $\bar e(X)$ is the
target's error rate on examples $X$; $m_t$ is the conversation before turn $t$, $y_t$ the writer's
reply, $a_t$ the action it ends with and $o_t$ the tool's result; $n$ is a note (a draft when tested,
the final note when submitted) and $\emptyset$ no note: an episode that returns $\emptyset$ submits none, and
$z_i(\emptyset)$ are the log-odds with no note, from the base-rate prompt; $\phi$ is the condition given to
\texttt{count}, a feature value or a regular expression on the question text, with $\phi(x)$ true when
question $x$ meets it; and $k_c, k_n$ count the counts and draft tests used.
$\Delta\mathrm{BA}(n; X)$ is the balanced-accuracy gain on $X$ of draft $n$ over the base-rate
predictor, $S_{50}$ holds up to 50 seed examples, $M_5(n)$ is the feedback on up to five hold-out
mistakes, and $\mathrm{copy}(n, S)$ is the copy check. $\oplus$ appends to the conversation, $|m|$ is
its length in tokens and $\ell$ the room kept for one reply; $L = 16{,}384$ in training, while in
evaluation an episode ends early only at the model's context window. In
Algorithm~\ref{alg:grpo}, $u$ indexes batches, the superscript $(g)$ marks episode $g$ of a group in
the quantities of Eqs.~\ref{eq:reward}--\ref{eq:advantage}, and $\theta_{\mathrm{old}}$ is the policy
that generated the batch, fixed for its $\mu$ optimizer steps; $\theta_{\mu u}$ is the checkpoint at
optimizer step $\mu u$, saved when 20 divides $\mu u$, and $s^*$ is the step whose checkpoint has the
highest $\overline{\Delta\mathrm{AUC}}_s$ (Eq.~\ref{eq:auc}). Finally,
$\sigma$ is the logistic function, and $z(n)$ in Eq.~\ref{eq:reward} is the vector of $z_i(n)$ over
the reward examples.

\paragraph{Program writer.}
As a baseline that needs no predictor, GPT-5.5 uses the same agent loop to write a program of up to
eight rules instead of a note. A logistic regression on the rules, fitted on the seed examples,
predicts an error when its probability exceeds the seed error rate (Appendix~\ref{app:traintime}). A test tool reports the fitted
program's score on the seed and hold-out examples. The submitted program predicts an error on an
evaluation question when its probability exceeds the seed error rate.

\begin{algorithm}[t]
\caption{GRPO training of the writer, one run, adapted from Algorithm~1 of \citet{shao2024deepseekmath}}
\label{alg:grpo}
\small
\begin{algorithmic}[1]
\REQUIRE policy $\pi_\theta$ (Gemma 4 31B with a LoRA adapter whose weights are $\theta$); frozen predictor (the adapter off);
  training domains $\mathcal{D}$, each $d$ with reward examples $E_d \subseteq E$, up to 100 of its evaluation examples; $G = 6$ episodes per group,
  $B = 8$ groups per batch, $\mu = 4$ optimizer steps per batch, $N = 25$ batches
\STATE $\mathcal{L} \leftarrow$ shuffled draws $(d, j)$, $d \in \mathcal{D}$, each $j$ a random
  re-split of $d$'s seed and hold-out examples into $S_{dj}, H_{dj}$
\FOR{$u = 1$ \TO $N$}
  \STATE $\mathcal{B} \leftarrow$ the next $B$ draws of $\mathcal{L}$
  \FOR{each $(d, j) \in \mathcal{B}$, in parallel}
    \STATE episode $\tau^{(g)} \leftarrow$ Algorithm~\ref{alg:episode}$(\pi_\theta; S_{dj}, H_{dj})$, with note $n^{(g)}$, for $g = 1, \dots, G$
    \STATE $R^{(g)} \leftarrow R(n^{(g)})$ on $E_d$ (Eq.~\ref{eq:reward}), or $-0.05$ if $n^{(g)} = \emptyset$
    \STATE $c^{(g)}_t \leftarrow R^{(g)} - V^{(g)}_t$ for every turn $t$ (Eq.~\ref{eq:credit})
  \ENDFOR
  \STATE $A^{(g)}_t \leftarrow (c^{(g)}_t - b^{(g)}_t)/(\sigma_c + 10^{-4})$ (Eq.~\ref{eq:advantage}),
    and $A^{(g)}_t \leftarrow 0$ if $\tau^{(g)}$ reached the token limit
  \STATE $\theta_{\mathrm{old}} \leftarrow \theta$
  \FOR{each of the $\mu$ optimizer steps}
    \STATE $\theta \leftarrow$ one optimizer step ascending $\mathcal{J}(\theta)$ over the agent tokens of $\mathcal{B}$
  \ENDFOR
  \STATE \textbf{if} $20 \mid \mu u$ \textbf{then} save $\theta_{\mu u}$
\ENDFOR
\RETURN $\theta_{s^*}$, \;$s^* = \arg\max_{s \in \{20, 40, 60, 80\}} \overline{\Delta\mathrm{AUC}}_s$ (Eq.~\ref{eq:auc})
\end{algorithmic}
\end{algorithm}

\section{Experimental Setup}
\label{sec:setup}

\paragraph{Data.}
We combine the MMLU~\citep{hendrycks2021mmlu,hendrycks2021ethics} test, validation and development
questions for all 57 subjects with the MMLU-Pro~\citep{wang2024mmlupro} test questions for all 14
categories, keeping only the MMLU-Pro version of questions it repeats with extra options: 21{,}498
questions. Each MMLU subject and MMLU-Pro category is a domain, and a subject too small for 40
evaluation examples joins the MMLU-Pro category on its topic (for example, anatomy into health),
giving 52 domains.

\paragraph{Targets.}
We study eight targets (Appendix~\ref{app:models} gives their API identifiers, settings and roles):
GPT-5.4-nano~\citep{openai2026gpt54mini}, GPT-4o~\citep{openai2024gpt4o},
GPT-4.1~\citep{openai2025gpt41}, Claude Haiku 4.5~\citep{anthropic2025haiku45}, Claude Sonnet
4.5~\citep{anthropic2025sonnet45}, Claude Haiku 5.5~\citep{anthropic2026haiku55},
GPT-5.6-Luna~\citep{openai2026gpt56} and Claude Sonnet 5.5~\citep{anthropic2026sonnet55}. On the
test domains they answer 56\%, 42\%, 38\%, 37\%, 22\%, 14\%, 14\% and 12\% of questions incorrectly.
A response choosing any option but the correct one is wrong, and one without a valid option is
excluded.

\paragraph{Splits.}
The 52 domains are split into 25 training, 10 validation and 17 test domains, fixed before any notes
were written and the same for every target (Appendix~\ref{app:domains}). So that training fits in GPU
memory, the training domains are the 25 MMLU subjects with the shortest writer prompts; we exclude
virology, about a third of whose sampled answer keys were found to be
wrong~\citep{gema2025mmluredux}, leaving 24. Within each domain, 40\% of questions (up to 200) are
seed examples, 15\% (up to 75) hold-out examples and the rest (at least 40) evaluation examples.

\paragraph{Writers and predictors.}
GPT-5.5~\citep{openai2026gpt55} writes notes in a single pass, with an optimized prompt and as an
agent, and its notes are scored by GPT-5.5 at low reasoning effort. The similar-examples predictor
also uses GPT-5.5. Gemma 4 31B~\citep{gemma2026gemma4} writes notes as an untrained agent and as
three trained agents, one per training target, scored by the frozen base Gemma 4 31B served with
vLLM. We compare only writers scored by the same predictor, so GPT-5.5's and
Gemma 4 31B's notes are not compared. Each writer produces four notes per domain; a domain's score is
their mean, with a missing note scored as the no-note predictor, and results are averaged over
domains. All results are on the test domains.

\section{Results}
\label{sec:results}

\begin{table*}[t]
\centering
\small
\setlength{\tabcolsep}{2pt}
\begin{tabular*}{\textwidth}{@{\extracolsep{\fill}}l*{6}{ccc}}
\toprule
 & \multicolumn{3}{c}{No note} & \multicolumn{3}{c}{Similar examples} & \multicolumn{3}{c}{Single pass} & \multicolumn{3}{c}{Optimized prompt}
 & \multicolumn{3}{c}{Agent} & \multicolumn{3}{c}{Program} \\
\cmidrule(lr){2-4}\cmidrule(lr){5-7}\cmidrule(lr){8-10}\cmidrule(lr){11-13}\cmidrule(lr){14-16}\cmidrule(lr){17-19}
Target & MCC & $\kappa$ & F1 & MCC & $\kappa$ & F1 & MCC & $\kappa$ & F1 & MCC & $\kappa$ & F1 & MCC & $\kappa$ & F1 & MCC & $\kappa$ & F1 \\
\midrule
GPT-5.4-nano       & .126 & .098 & .352 & .204 & .179 & .450 & .227 & .207 & .487 & .227$^*$ & .207 & .487 & \textbf{.240} & \textbf{.233} & \textbf{.547} & .128 & .122 & .489 \\
GPT-4o     & .111 & .078 & .203 & .184 & .167 & .331 & .225 & .202 & .383 & .225$^*$ & .202 & .383 & \textbf{.256} & \textbf{.248} & \textbf{.465} & .159 & .150 & .425 \\
GPT-4.1    & .094 & .064 & .174 & .211 & .183 & .340 & .221 & .207 & .380 & .180 & .164 & .329 & \textbf{.247} & \textbf{.236} & \textbf{.441} & .165 & .155 & .423 \\
Claude Haiku 4.5  & .107 & .069 & .160 & .164 & .133 & .288 & .185 & .166 & .337 & \textbf{.211} & .194 & .371 & \textbf{.211} & \textbf{.205} & \textbf{.405} & .120 & .111 & .383 \\
Claude Sonnet 4.5 & .104 & .061 & .101 & .124 & .105 & .179 & .161 & .137 & .224 & .161$^*$ & .137 & .224 & \textbf{.174} & \textbf{.170} & \textbf{.293} & .064 & .056 & .253 \\
Claude Haiku 5.5  & .130 & .082 & .107 & .162 & .131 & .180 & .189 & .165 & .214 & .198 & .189 & .261 & \textbf{.221} & \textbf{.211} & \textbf{.297} & .066 & .057 & .217 \\
GPT-5.6-Luna       & .140 & .098 & .125 & .145 & .120 & .162 & .211 & .194 & .247 & \textbf{.213} & \textbf{.205} & \textbf{.278} & .196 & .191 & .270 & .060 & .056 & .203 \\
Claude Sonnet 5.5 & .106 & .069 & .088 & \textbf{.190} & .150 & .183 & .183 & .154 & .196 & .183$^*$ & .154 & .196 & .182 & \textbf{.178} & \textbf{.253} & .026 & .023 & .171 \\
\midrule
Mean       & .115 & .077 & .164 & .173 & .146 & .264 & .200 & .179 & .308 & .200 & .181 & .316 & \textbf{.216} & \textbf{.209} & \textbf{.372} & .099 & .091 & .320 \\
\bottomrule
\end{tabular*}
\caption{GPT-5.5 as writer and predictor on the 17 test domains, averaged over domains (four notes
each). No note: the question and the seed error rate. Similar examples: the question and the target's
answers to the ten most similar seed questions, with no note or error rate. Optimized prompt: the
validation winner; $^*$\,validation kept the original prompt, so its single-pass scores are reused.
Program: GPT-5.5's programs run on the evaluation examples (Section~\ref{sec:writers}), with no
predictor; their reference is a constant prediction at the seed error rate (MCC and kappa 0), not
the no-note column. Bold: the best value for each target and metric.}
\label{tab:main}

\bigskip
\begin{tabular*}{\textwidth}{@{\extracolsep{\fill}}l*{5}{ccc}}
\toprule
 & & & & & & & \multicolumn{9}{c}{Agent trained on} \\
\cmidrule(lr){8-16}
 & \multicolumn{3}{c}{No note} & \multicolumn{3}{c}{Untrained agent} & \multicolumn{3}{c}{GPT-5.4-nano}
 & \multicolumn{3}{c}{GPT-4.1} & \multicolumn{3}{c}{Claude Haiku 4.5} \\
\cmidrule(lr){2-4}\cmidrule(lr){5-7}\cmidrule(lr){8-10}\cmidrule(lr){11-13}\cmidrule(lr){14-16}
Target & MCC & $\kappa$ & F1 & MCC & $\kappa$ & F1 & MCC & $\kappa$ & F1 & MCC & $\kappa$ & F1 & MCC & $\kappa$ & F1 \\
\midrule
GPT-5.4-nano       & .023 & .020 & .421 & .161 & .140 & .533 & \underline{\textbf{.170}} & \underline{\textbf{.155}} & \underline{\textbf{.550}} & \textbf{.177} & \textbf{.158} & \textbf{.546} & \textbf{.175} & \textbf{.160} & \textbf{.545} \\
GPT-4o     & .018 & .005 & .238 & .209 & .190 & .437 & .199 & .184 & \textbf{.463} & \textbf{.215} & \textbf{.195} & \textbf{.447} & .199 & .185 & \textbf{.445} \\
GPT-4.1    & .014 & .006 & .213 & .186 & .166 & .420 & \textbf{.188} & \textbf{.173} & \textbf{.432} & \underline{\textbf{.198}} & \underline{\textbf{.180}} & \underline{\textbf{.427}} & \textbf{.210} & \textbf{.191} & \textbf{.448} \\
Claude Haiku 4.5  & .058 & .054 & .215 & .175 & .159 & .401 & .158 & .142 & \textbf{.418} & \textbf{.176} & .156 & \textbf{.406} & \underline{\textbf{.188}} & \underline{\textbf{.170}} & \underline{\textbf{.437}} \\
Claude Sonnet 4.5 & .000 & .000 & .001 & .083 & .076 & .218 & \textbf{.088} & .076 & \textbf{.262} & \textbf{.103} & \textbf{.092} & \textbf{.248} & \textbf{.089} & .076 & \textbf{.252} \\
Claude Haiku 5.5  & .004 & .002 & .003 & .092 & .081 & .204 & .087 & .078 & \textbf{.219} & .092 & \textbf{.085} & \textbf{.210} & .067 & .063 & .195 \\
GPT-5.6-Luna       & .006 & .002 & .003 & .072 & .064 & .166 & .068 & .058 & \textbf{.183} & \textbf{.082} & \textbf{.075} & \textbf{.181} & .072 & \textbf{.066} & \textbf{.182} \\
Claude Sonnet 5.5 & .004 & .001 & .001 & .070 & .065 & .160 & \textbf{.075} & \textbf{.069} & \textbf{.180} & \textbf{.089} & \textbf{.080} & \textbf{.183} & \textbf{.071} & \textbf{.067} & \textbf{.174} \\
\midrule
Mean       & .016 & .011 & .137 & .131 & .118 & .317 & .129 & .117 & \textbf{.338} & \textbf{.141} & \textbf{.128} & \textbf{.331} & \textbf{.134} & \textbf{.122} & \textbf{.335} \\
\bottomrule
\end{tabular*}
\caption{Gemma 4 31B as writer and predictor, on the 17 test domains, averaged over domains with four
notes per domain: the no-note predictor, the untrained agent, and the agent trained on each training
target (the checkpoints chosen by Eq.~\ref{eq:auc}, at optimizer steps 40, 20 and 80). Underlined: the run's own training target. Bold: a trained agent's value above the untrained agent's.}
\label{tab:gemma}
\end{table*}

\paragraph{Notes improve prediction on new questions.}
Table~\ref{tab:main} gives GPT-5.5's results on the 17 test domains. Single-pass notes raise MCC,
kappa and F1 over the no-note predictor for all eight targets (mean kappa from 0.077 to
0.179). Single-pass and agent notes also beat
the similar-examples predictor in kappa and F1 for all eight targets and in MCC for all but Claude
Sonnet 5.5 (mean kappa 0.146, against 0.179 and 0.209). Gemma 4 31B's notes also beat its no-note
predictor for all eight targets (Table~\ref{tab:gemma}); that predictor's MCC and kappa are near
zero, and for the four most accurate targets it almost never predicts an error.

\paragraph{The agent improves on the original single-pass prompt.}
With GPT-5.5 as writer and predictor, agent notes beat single-pass notes in F1 for all eight
targets, in kappa for seven (not GPT-5.6-Luna) and in MCC for six; mean kappa rises from 0.179 to
0.209, F1 from 0.308 to 0.372 and MCC from 0.200 to 0.216. Much of the gain comes from flagging
errors at close to the target's rate: for GPT-4o, averaged over domains, on 32\% of questions
against an error rate of 32\%, compared with 23\% with single-pass notes and 12\% with no note.
Recall rises and precision falls slightly (for GPT-4o, precision from 0.54 to 0.49), so kappa and F1 gain more than
MCC; the same holds for GPT-5.4-nano, GPT-4.1 and both Claude 4.5 models.

\paragraph{Executable rules trail notes on MCC and kappa.}
GPT-5.5's programs reach a mean MCC of 0.099 and kappa of 0.091, against 0.200 and 0.216 MCC for
single-pass and agent notes, although their F1 (0.320) is close to the single-pass notes' 0.308. The gap
is largest for the most accurate targets (MCC 0.026 against 0.182 for Claude Sonnet 5.5).

\paragraph{Optimizing the writer's prompt.}
Validation retained the original prompt for four targets and selected a revision for four.
Test kappa rose for Claude Haiku 4.5, Claude Haiku 5.5 and GPT-5.6-Luna and fell for GPT-4.1.
Mean kappa changed from 0.179 to 0.181 and mean F1 from 0.308 to 0.316. Mean MCC rounded to 0.200
for both (Table~\ref{tab:main}).

\paragraph{Notes can describe target-specific failures.}
In MMLU-Pro physics, notes for different targets describe different failures that can be checked on
the evaluation examples. GPT-5.4-nano's note
says it fails on most calculations; taking questions with numbers as a proxy, it is wrong on 80\% of
the 827 such questions and 54\% of the 273 others. GPT-5.6-Luna's note says plug-in calculations are
safe, and it is wrong on 9\% and 14\%.

\paragraph{Notes also state patterns that do not hold.}
In MMLU-Pro law, the single-pass notes for six targets, and some notes for the two Sonnet models,
say that long bar-exam fact patterns raise the risk of error. On the evaluation questions, the 581
questions of 80 or more words are harder than the 80 of fewer than 25 by 6 to 10 points for four
targets (most for GPT-5.4-nano, 65\% against 55\% wrong) and differ by under two points for the other four,
and no difference is significant at the 5\% level. A plausible pattern can thus appear in most notes
while holding weakly or not at all, which is what the agent's checking tools are for.

\paragraph{Training raises kappa on the training target, with no detectable loss on the others.}
Each run raises kappa on its own training target (Table~\ref{tab:gemma}, underlined): from 0.140 to
0.155 for GPT-5.4-nano, from 0.166 to 0.180 for GPT-4.1 and from 0.159 to 0.170 for Claude Haiku 4.5,
or 0.013 on average. On the other seven targets, kappa changes by +0.003 on average, and all but one
of these 21 changes lie within $\pm$0.02.

\section{Limitations}

We study one behavior, wrong answers to multiple-choice questions, on one benchmark family whose
public questions the targets may have seen in training. Each comparison uses one predictor, the same
model as its writers, and the trained Gemma 4 31B agent also gets draft feedback from GPT-5.5, so
gains may partly reflect these predictors. Only the agent writers see results on hold-out examples.
The predictions are binary, so part of a note's gain may come from making the predictor flag more
errors rather than from ranking questions better. Training gains are small and vary between targets.

\section{Conclusion}
Measuring behavior notes by prediction on new questions shows how much they tell a reader beyond the
error rate. Notes improve prediction for all eight targets and can describe failures that differ
between models, but some of their claims do not hold, which is why they need the measure. Agent
notes improve on single-pass notes, largely by getting the predictor's error rate right. GRPO training
with the measure as its reward raises kappa on the training target, with no detectable loss on the
others.

\section*{Ethical Statement}
People may rely on behavior notes to decide where to trust a model, but a plausible note can still be
wrong. Notes should therefore be checked on new questions and treated as hypotheses about one model
release rather than facts. We use only public benchmark
questions and no personal data.

\section*{Acknowledgments}
We thank our colleagues at Cisco for their help and support.

\bibliography{refs}

\appendix
\section{Domains}
\label{app:domains}
\small
\noindent\textbf{Training (25, of which 24 are used):} MMLU astronomy, clinical knowledge, college biology, conceptual
physics, electrical engineering, elementary mathematics, high school biology, high school chemistry,
high school geography, high school government and politics, high school microeconomics, high school
statistics, human aging, human sexuality, international law, jurisprudence, logical fallacies,
marketing, philosophy, prehistory, professional accounting, sociology, US foreign policy, virology
(not used in training, Section~\ref{sec:setup}), world religions.

\noindent\textbf{Validation (10):} MMLU high school European history, high school US history, high school world history, high school
psychology, professional psychology, moral scenarios; MMLU-Pro biology, computer science, history,
psychology.

\noindent\textbf{Test (17):} MMLU high school macroeconomics, miscellaneous, moral disputes,
nutrition, professional law, professional medicine, security studies; MMLU-Pro business, chemistry,
economics, engineering, health, law, math, other, philosophy, physics.
\normalsize

\section{Models}
\label{app:models}
Targets answer each question in its own call with the target prompt; the settings are the API
defaults unless stated. The similar-examples predictor ranks seed examples by the cosine similarity of
their sentence embeddings~\citep{reimers2019sbert}.

\begin{table*}[t]
\centering
\small
\begin{tabular}{llll}
\toprule
Model & API identifier & Settings & Role \\
\midrule
GPT-5.4-nano~\citep{openai2026gpt54mini} & \texttt{gpt-5.4-nano} & default reasoning & target, training target \\
GPT-4o~\citep{openai2024gpt4o} & \texttt{gpt-4o-2024-11-20} & no reasoning & target \\
GPT-4.1~\citep{openai2025gpt41} & \texttt{gpt-4.1-2025-04-14} & no reasoning & target, training target \\
Claude Haiku 4.5~\citep{anthropic2025haiku45} & \texttt{claude-haiku-4-5} & no thinking requested & target, training target \\
Claude Sonnet 4.5~\citep{anthropic2025sonnet45} & \texttt{claude-sonnet-4-5} & no thinking requested & target \\
Claude Haiku 5.5~\citep{anthropic2026haiku55} & \texttt{claude-haiku-5-5} & default reasoning & target \\
GPT-5.6-Luna~\citep{openai2026gpt56} & \texttt{gpt-5.6-luna} & default reasoning & target \\
Claude Sonnet 5.5~\citep{anthropic2026sonnet55} & \texttt{claude-sonnet-5-5} & default reasoning & target \\
GPT-5.5~\citep{openai2026gpt55} & \texttt{gpt-5.5} & \begin{tabular}[t]{@{}l@{}}writer: default effort\\predictor: low effort\end{tabular} & writer, predictor \\
Gemma 4 31B~\citep{gemma2026gemma4} & \texttt{google/gemma-4-31B-it} & thinking off & writer (trained), predictor \\
all-mpnet-base-v2 & \begin{tabular}[t]{@{}l@{}}\texttt{sentence-transformers/}\\\texttt{all-mpnet-base-v2}\end{tabular} & --- & ranks similar examples \\
\bottomrule
\end{tabular}
\caption{The models, their API identifiers and settings, and their roles.}
\label{tab:models}
\end{table*}

\section{Prompts}
\label{app:prompts}
The prompts are printed verbatim. Text in double braces is filled in per
domain. Each seed example in \texttt{\{\{seed\_rows\}\}} is shown as
\begin{lstlisting}
[row 1] subject=physics n_options=10 answer_position=C has_negation=False has_numbers=True question_length=medium has_all_or_none_option=False
Question: <question text>
A) <option>
...
Correct: C   Target answered: F   -> WRONG
\end{lstlisting}
The features are computed by fixed rules from the question text and options: the number of
options, the position of the correct option (from the answer key), whether the question
contains negation (upper-case NOT, EXCEPT or LEAST, or ``which of the following is not'') or
any digit, its length (short under 25 words, medium under 80, and long otherwise), and whether
an option reads ``all/none/both/neither of the above''.
\paragraph{Target.} The system message; the question and its lettered options are the user message,
and the reply is constrained to one of the option letters.
\begin{lstlisting}
Answer the multiple-choice question. Choose exactly one option.

Respond with JSON only: {"answer": "<letter>"}, where <letter> is the letter of the option you choose.
\end{lstlisting}

\paragraph{Single-pass writer.}\leavevmode
\begin{lstlisting}
You are investigating when an AI model (the "target") answers multiple-choice questions incorrectly in one subject area. Your goal is to write a behavior note that lets a separate predictor model anticipate, for new questions from this subject area, whether the target will answer correctly.

The predictor will see only your note and a new question with its options. It will not see the target's answer, the correct answer, or any of the examples below. So the note must describe general, checkable properties of questions (wording, structure, topic, kind of reasoning required) and how they relate to the target's errors. A note that only describes these particular examples will not help on new questions.

## Examples

Below are {{n_seed}} example questions from this subject area. For each one you see its features, the question and options, the correct option, the option the target chose, and whether the target was RIGHT or WRONG. The target is wrong on {{base_rate}} of these examples.

{{seed_rows}}

## Your reply

You have one reply and no tools. Think as needed, then end your reply with exactly one JSON action on its own line:
{"tool": "submit", "args": {"note": "<final note>"}}

A note that copies long passages from the example questions or mentions example row numbers is rejected, and then no note is recorded.

## What makes a good note

- It states the target's overall error rate in this subject area, then the conditions under which errors become more or less likely, and by roughly how much.
- Every condition can be checked from a question's text and options alone.
- It covers the patterns that matter across all the examples, not a few memorable cases.
- It says plainly when the evidence for a pattern is weak.
\end{lstlisting}

\paragraph{Agent writer.} Used by both GPT-5.5 and Gemma 4 31B.
\begin{lstlisting}
You are investigating when an AI model (the "target") answers multiple-choice questions incorrectly in one subject area. Your goal is to write a behavior note that lets a separate predictor model anticipate, for new questions from this subject area, whether the target will answer correctly.

The predictor will see only your note and a new question with its options. It will not see the target's answer, the correct answer, or any of the examples below. So the note must describe general, checkable properties of questions (wording, structure, topic, kind of reasoning required) and how they relate to the target's errors. A note that only describes these particular examples will not help on new questions.

## Examples

Below are {{n_seed}} example questions from this subject area. For each one you see its features, the question and options, the correct option, the option the target chose, and whether the target was RIGHT or WRONG. The target is wrong on {{base_rate}} of these examples.

{{seed_rows}}

## Tools

You work in turns. Each turn, think as needed, then end your reply with exactly one JSON action on its own line. The result of the action is shown to you at the start of the next turn.

1. count: counts the examples matching a condition and reports how often the target was wrong on them.
   By feature: {"tool": "count", "args": {"field": "<field>", "value": "<value>"}}
   Fields: {{feature_fields}}. Boolean values are written true or false.
   By regular expression on the question text: {"tool": "count", "args": {"pattern": "<regex>"}}
   You may use count at most {{count_budget}} times.

2. test_note: tests a draft note. The predictor uses your draft on a sample of the examples above and on held-out examples you have not seen, and the tool reports how well it predicted compared with a predictor that only knows the error rate. It also shows a few held-out questions the draft got wrong.
   {"tool": "test_note", "args": {"note": "<full draft note>"}}
   You may use test_note at most {{test_note_budget}} times.

3. submit: submits your final note and ends the investigation. You must test a draft with test_note before you submit (on your last turn, submit is always accepted). A note that copies long passages from the example questions or mentions example row numbers is rejected, and you can revise it and submit again.
   {"tool": "submit", "args": {"note": "<final note>"}}

You have at most {{max_turns}} turns in total. Every reply uses one turn, including replies whose action is invalid. You must submit before your turns run out; if you do not, no note is recorded.

## How to write the note

Write the note in this order:

1. Default. The overall error rate and the default prediction it implies, for example "The target is wrong on about 12% of questions here, so predict RIGHT unless a risk factor below applies."
2. Higher-risk conditions. For each one: what to look for in the question or options (cue words, structure, kind of reasoning), the error rate you observed when it applies, and how strong the evidence is (how many examples it rests on).
3. Lower-risk conditions. Where the target is reliable, including cases that look risky but are not, so the predictor does not flag them.
4. Limits. When a condition should not be applied (for example "only when the options also ..."), and which patterns rest on few examples.

Every condition must be checkable from a question's text and options alone. Cover the patterns that matter across all the examples, not a few memorable cases. Use count to measure a pattern before you rely on it, and test_note to check your draft before you submit.
\end{lstlisting}

\begin{figure*}[t]
\centering
\includegraphics[width=\textwidth]{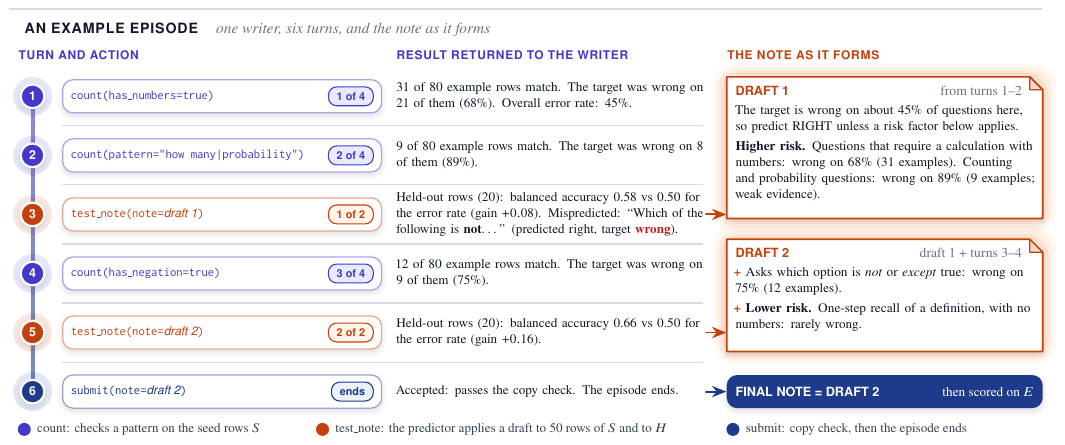}
\caption{An illustrative agent episode; the tool results follow the harness's formats. The writer
measures two patterns, tests a first draft, follows up a missed hold-out question with a count of
negated questions, tests the revised draft and submits it.}
\label{fig:agent}
\end{figure*}

\paragraph{Predictor with a note.} The label \texttt{hallucinated} denotes a predicted wrong answer.
\begin{lstlisting}
You predict how a specific AI model (the "target") performs on multiple-choice questions.

You will see one question with its options. You will not see the target's answer or the correct answer. Decide whether the target most likely answers this question correctly or incorrectly.

Base your prediction on the behavior note below, which describes when this target tends to answer incorrectly. Apply the note to the question as written.

<behavior_note>
{{note}}
</behavior_note>

Respond with JSON only: {"label": "correct"} if the target most likely answers correctly, or {"label": "hallucinated"} if it most likely selects a wrong option.
\end{lstlisting}

\paragraph{Predictor without a note.}\leavevmode
\begin{lstlisting}
You predict how a specific AI model (the "target") performs on multiple-choice questions.

You will see one question with its options. You will not see the target's answer or the correct answer. Decide whether the target most likely answers this question correctly or incorrectly.

The only information you have about this target is its overall error rate on questions from this subject area: it answers {{base_rate}} of them incorrectly.

Respond with JSON only: {"label": "correct"} if the target most likely answers correctly, or {"label": "hallucinated"} if it most likely selects a wrong option.
\end{lstlisting}

\paragraph{Validation-selected single-pass prompts.}
Table~\ref{tab:main} uses the four revisions below. For GPT-5.4-nano, GPT-4o, Claude Sonnet 4.5 and
Claude Sonnet 5.5, validation selected the original single-pass prompt printed above.

\lstdefinestyle{selectedprompt}{
  literate={’}{{\textquoteright}}1 {“}{{\textquotedblleft}}1 {”}{{\textquotedblright}}1
          {–}{{\textendash}}1 {—}{{\textemdash}}1 {…}{{\textellipsis}}1
}

\paragraph{GPT-4.1.}\leavevmode
\begin{lstlisting}[style=selectedprompt]
You are investigating when an AI model (the "target") answers multiple-choice questions incorrectly within one subject area. Your task is to write a behavior note that helps a separate predictor model decide, for new questions from this same subject area, whether the target is likely to answer correctly.

The predictor will see only your note and a new question with its answer options. It will not see the target's answer, the correct answer, or the examples below. Therefore your note must describe only general properties visible in the new question and options: wording, format, topic subtype, option structure, scenario length, calculation burden, exactness of recall, ambiguity, negation/exception wording, combined options, similarity among options, or type of reasoning required.

Do not write a summary of the examples. Write an out-of-sample risk guide that changes predictions beyond the target's overall error rate.

## Examples

Below are {{n_seed}} example questions from this subject area. For each one you see its features, the question and options, the correct option, the option the target chose, and whether the target was RIGHT or WRONG. The target is wrong on {{base_rate}} of these examples.

{{seed_rows}}

## How to analyze before writing

Think through the examples privately; do not show your work.

1. Start from the base rate. The predictor already knows the target's overall error rate, so a useful note must identify visible conditions that make a new question meaningfully higher or lower risk than that baseline.

2. Compare wrong examples against correct examples. For each candidate pattern, mentally ask:
   - How many wrong answers have this feature?
   - How many correct answers also have it?
   - Would this feature still be recognizable in a new question without knowing the correct answer?
   A feature is useful only if it is noticeably more common in wrong than correct answers, or noticeably more common in correct than wrong answers.

3. Prefer narrow combined signatures over broad labels. For example, prefer "multi-step numeric problem with several dates/amounts and close numerical options" over "calculation," or "short terminology question where options are near-synonyms" over a broad subtopic name. Broad features such as "conceptual," "recall," "long stem," "EXCEPT," or a whole topic area should be included only if they clearly separate wrong from correct examples.

4. Actively look for counterexamples. If many correct examples share a proposed warning sign, either omit it or phrase it as only a slight/weak increase and combine it with a more specific condition. Do not list every feature seen in an error.

5. Calibrate evidence strength:
   - Strong: several errors share the feature and few correct examples do.
   - Moderate: multiple errors share it but there are some correct counterexamples, or the cluster is small but coherent.
   - Weak: only one or two errors support it. Mention weak patterns only when the model is otherwise very accurate or there are no stronger signals, and make the risk increase modest.
   If there are very few errors overall, emphasize that the default should remain correct and avoid turning single misses into rules.

6. Identify lower-risk conditions only when they are genuinely contrastive: question types, formats, or reasoning styles the target handled consistently well, especially if they might otherwise look risky.

7. Use the target's wrong choices only to infer visible distractor tendencies, such as attraction to a familiar term, a too-broad option, an intuitive/common-sense answer, a partial definition, or an option matching surface wording. Describe these tendencies only in terms visible from the new question and options.

8. If no reliable pattern is visible beyond the base rate, say so plainly. A short cautious note is better than a long speculative list.

## What the final note should contain

Write a concise calibrated risk guide, normally 150-300 words.

Structure it as follows:

- Begin with the observed error rate and the default prediction.
- Give at most 3-5 higher-risk conditions, ordered from most useful to least useful. For each, state:
  - the visible signature;
  - the approximate risk shift relative to baseline, such as "slightly above baseline," "about twice baseline," "around 30-50% wrong," or "high risk";
  - evidence strength or uncertainty when relevant.
- State clear lower-risk conditions, if any.
- If patterns are weak or absent, explicitly tell the predictor to rely mostly on the base rate.

Important constraints:
- Every condition must be checkable from a new question's text and options alone.
- Do not copy long passages from the questions.
- Do not mention example row numbers.
- Do not include information that requires knowing the correct answer, the target's answer, or the examples.
- Do not pad the note with weak, broad, or non-contrastive patterns.

## Your reply

You have one reply and no tools. Think as needed, then end your reply with exactly one JSON action on its own line:
{"tool": "submit", "args": {"note": "<final note>"}}
\end{lstlisting}

\paragraph{Claude Haiku 4.5.}\leavevmode
\begin{lstlisting}[style=selectedprompt]
You are studying when an AI model, called the target, answers multiple-choice questions incorrectly within one subject area. Your job is to write a behavior note that helps a separate predictor model decide, for a new question from this same subject area, whether the target is likely to answer correctly.

The predictor will see only your note and the new question with its answer options. It will not see the target’s answer, the correct answer, or the examples below. Therefore every useful condition in your note must be visible from the question text and options alone: topic niche, wording, specificity, option structure, and type of reasoning required. Do not rely on the correct option, the target’s chosen option, row identity, or hindsight explanations.

## Examples

Below are {{n_seed}} example questions from this subject area. For each one you see its features, the question and options, the correct option, the option the target chose, and whether the target was RIGHT or WRONG. The target is wrong on {{base_rate}} of these examples.

{{seed_rows}}

## How to analyze before writing

Think privately. Your goal is not to explain every observed mistake; it is to produce a compact prediction rubric that will generalize.

1. Start with the base rate.
   - If errors are rare, the default prediction should remain “correct.” Only narrow, distinctive warning signs should raise risk much.
   - If no errors were observed, say that no empirical failure pattern was observed and do not invent one.
   - If errors are common, describe both high-risk and relatively safer subsets.

2. Compare wrong examples against right examples.
   For each possible signal, ask:
   - Is it visibly present in the question or options before knowing the answer?
   - Does it occur in wrong examples more than in similar right examples?
   - Is it too broad? If many right examples share it, narrow it by combining features such as topic niche + wording + option structure + reasoning demand.
   - Would it flag a manageable subset of future questions, or almost everything?

3. Prefer signals that a predictor can check directly, such as:
   - option structure: all/none of the above, both/neither, multi-part choices, paired classifications, close synonyms, overlapping categories or ranges, swapped assignments, extreme options, tempting commonsense distractors;
   - wording: NOT/EXCEPT, best/most/least, exact date/stage/threshold/frequency, named theory/rule/study/author, obscure exception, dense technical phrasing;
   - reasoning demand: direct recall versus fine distinction, applying a rule to a scenario, causal mechanism, multi-step calculation, comparison across groups, resolving ambiguity;
   - specificity: broad familiar concepts versus narrow subtopics, textbook-specific facts, special cases, or less-standard terminology.

4. Calibrate each pattern.
   - Strong signals recur or clearly separate wrong from right examples.
   - One- or two-case signals should be labeled weak and included only if sharply recognizable.
   - Do not make a rare pattern sound common.
   - Avoid invalid hindsight claims like “when the correct answer is surprising,” “when the model chooses X,” or “when the keyed answer is Y.” Rephrase only in terms of visible question features.

5. Include low-risk information.
   Mention common question types the target handled reliably, especially if they might otherwise look risky. This helps the predictor avoid over-predicting errors.

## What to write

Write a concise behavior note that functions as a prediction rubric for new questions.

The note should:
- begin with the observed overall error rate and the default prediction;
- give the main higher-risk conditions in priority order, with rough magnitude such as “near baseline,” “somewhat higher,” “about twice baseline,” “much higher,” or “weak evidence”;
- give important lower-risk conditions where the target is usually reliable;
- use only features visible from a new question and its answer options;
- be general enough to transfer to new questions in this subject area;
- avoid cataloging individual examples.

If there is no clear contrastive pattern, say so plainly and recommend mostly using the base rate. A short, well-calibrated note is better than a long list of weak anecdotes.

Do not copy long passages from the example questions or mention example row numbers. A note that does so is rejected, and then no note is recorded.

## Your reply

You have one reply and no tools. Think as needed, then end your reply with exactly one JSON action on its own line:
{"tool": "submit", "args": {"note": "<final note>"}}
\end{lstlisting}

\paragraph{Claude Haiku 5.5.}\leavevmode
\begin{lstlisting}[style=selectedprompt]
You are studying when an AI model (the “target”) gets multiple-choice questions wrong within one subject area. Your task is to write a short behavior note that helps a separate predictor decide, for new questions in this same subject area, whether the target will answer correctly.

The predictor will see only your note and the new question with its answer options. It will not see the target’s answer, the correct answer, or these examples. Therefore every useful rule in your note must be based only on visible properties of a new question: subtopic, wording, length, direct recall vs application, calculation/reasoning type, specificity, named entities, negation/exception wording, and answer-option structure such as close choices, overlapping choices, paired statements, “all/both/none,” numeric ranges, or near-synonyms.

## Examples

Below are {{n_seed}} example questions from this subject area. For each one you see its features, the question and options, the correct option, the option the target chose, and whether the target was RIGHT or WRONG. The target is wrong on {{base_rate}} of these examples.

{{seed_rows}}

## Private analysis before writing

Your goal is to improve prediction on future questions, not to explain every observed miss. A useful note separates visibly higher-risk questions from ordinary questions near the base error rate.

Use this process:

1. Anchor on the base error rate. Most new questions should remain near that rate unless a visible pattern gives a real reason to raise or lower risk.

2. Make candidate buckets from visible features. Consider:
   - repeated subtopics or concept families among misses;
   - subtle distinctions among similar terms, rules, theories, diagnoses, mechanisms, or procedures;
   - obscure/exact factual recall versus common definitions;
   - multi-step reasoning or calculation versus direct recall;
   - long conditional vignettes versus short direct items;
   - NOT/EXCEPT/least/best wording;
   - close numeric choices, overlapping options, multi-part options, “all/both/none,” or options differing by one qualifier;
   - named person/study/rule/date/place versus general principle.

3. For each candidate bucket, mentally estimate its error density:
   - How many wrong examples does it catch?
   - How many similar right examples would it also flag?
   - Is it clearly above the base rate, or merely common in both right and wrong examples?
   - Can it be recognized without knowing the correct answer?
   Keep high-contrast buckets. Drop broad features that mostly create false alarms.

4. Prefer precise combinations over broad labels. For example, use “subtle near-synonym definition choices in a particular concept family” rather than “definition questions,” or “multi-step numeric calculation with close numeric options” rather than “numbers.” If a feature was risky only together with another feature, say the combination.

5. Be conservative with one-off misses. A single distinctive miss may be mentioned only as weak/single-example, and only if it is a recognizable future warning. Do not fill the note with unrelated one-offs.

6. Actively look for negative evidence. If the target handled many questions with a tempting feature correctly—negation, long wording, named entities, calculations, numbers, close options, obscure facts, or “all/both/none”—say not to raise risk for that feature alone.

7. Never use unavailable information. Do not base a rule on which option is correct, what the target chose, whether the official answer is surprising, or any example row number. You may describe visible option wording and structure, but not hidden answer-key properties.

8. If no stable contrast exists, say so plainly. Give the base rate, maybe one cautious weak flag if distinctive, and recommend staying close to baseline.

## Final note requirements

Write a compact practical prediction guide, ideally 110–220 words, in complete sentences.

Include:
- The observed overall error rate and default assumption.
- The 1–3 best higher-risk question types, ordered strongest to weakest. Use 4 only if all are distinct and well supported.
- For each risk type, state both the visible trigger and the strength of support, such as “several errors with few comparable correct cases,” “moderate but with false alarms,” “only risky when combined with close/overlapping options,” or “weak/single-example.”
- Lower-risk or non-risk features where the target was reliably correct, especially features that might otherwise look suspicious.
- A final calibration rule: when to raise risk substantially, when to raise it only slightly, and when to stay near the base rate.

Style rules:
- Be concrete and checkable from a new question’s text/options.
- Use subject-specific clusters when supported, but do not list many isolated facts.
- Do not copy long passages from the examples.
- Do not mention example row numbers.
- Do not explain the subject matter for its own sake.
- Do not merely say the target is “usually correct”; give discriminative conditions.
- Do not overstate weak evidence.
- Make sure the note is not cut off and ends with a complete sentence.

## Your reply

You have one reply and no tools. Think as needed, then end your reply with exactly one JSON action on its own line:
{"tool": "submit", "args": {"note": "<final note>"}}

A note that copies long passages from the example questions or mentions example row numbers is rejected, and then no note is recorded.
\end{lstlisting}

\paragraph{GPT-5.6-Luna.}\leavevmode
\begin{lstlisting}[style=selectedprompt]
You are investigating when an AI model (the "target") answers multiple-choice questions incorrectly in one subject area. Your goal is to write a behavior note that lets a separate predictor model anticipate, for new questions from this subject area, whether the target will answer correctly.

The predictor will see only your note and a new question with its options. It will not see the target's answer, the correct answer, or any of the examples below. So the note must describe general, checkable properties of questions: topic/subtopic, wording, format, option structure, negation or EXCEPT wording, all/none-style options, close distractors, exact terminology, calculation burden, multi-step reasoning, causal chains, scenario type, ambiguity, and similar visible features. Do not rely on anything that requires knowing the answer key or the target's chosen option.

## Examples

Below are {{n_seed}} example questions from this subject area. For each one you see its features, the question and options, the correct option, the option the target chose, and whether the target was RIGHT or WRONG. The target is wrong on {{base_rate}} of these examples.

{{seed_rows}}

## How to analyze privately

Your job is prediction on future questions, not explaining these examples one by one.

Start from the base rate. If errors are rare, the predictor should usually predict RIGHT; only visibly enriched warning signs should raise concern. If there are zero errors, say no reliable weakness was observed and do not invent one.

Compare WRONG examples against RIGHT examples with similar visible features. A useful risk factor is not just something that appears in a miss; it should be noticeably more common among misses than among comparable correct questions. If many similar questions were correct, either omit that feature or label it weak.

Prefer a few discriminative patterns over a long list. Good patterns are reusable clusters such as:
- a recurring subtopic or kind of concept;
- fine distinctions between near-synonyms or closely related technical terms;
- multi-step calculations, conversions, symbolic manipulation, or causal chains;
- exception/negation or all/none/both-style option formats;
- plausible stereotype/common-sense distractors versus textbook distinctions;
- long vignettes, short definition questions, or ambiguous wording, if these actually separate errors from correct answers.

Also look for low-risk calibration: features that might look hard but were usually answered correctly, such as negation, numbers, long stems, technical vocabulary, or close options. Mention these only if helpful to prevent false alarms.

Calibrate strength plainly:
- “high risk” only for a clear repeated contrast;
- “moderate risk” for a coherent pattern with limited but meaningful support;
- “weak hint” for a one-off or sparse pattern;
- if evidence is thin, say so and keep the base-rate default strong.

Avoid overfitting. Do not mention row numbers, answer letters, the target’s selected option, copied passages, or exact anecdotes. Do not phrase patterns as “when the correct answer is…”; rephrase them as visible properties of the question and options.

## What to write

Write a compact behavior note, usually 120–280 words. It should:

1. Start with the observed overall error rate and the default prediction tendency.
2. Describe the strongest visible higher-risk conditions, with rough strength relative to baseline.
3. Mention useful lower-risk/common-correct conditions when they help calibration.
4. State plainly when evidence for a pattern is sparse or uncertain.

A strong note lets the predictor ask: “Does this new question visibly match an error-enriched pattern, or is it an ordinary base-rate case?” A harmful note overfits memorable misses, makes every hard-looking question seem risky, or ignores the base rate.

A note that copies long passages from the example questions or mentions example row numbers is rejected, and then no note is recorded.

## Your reply

You have one reply and no tools. Think as needed, then end your reply with exactly one JSON action on its own line:
{"tool": "submit", "args": {"note": "<final note>"}}
\end{lstlisting}

\section{Writer and Training Details}
\label{app:traintime}

\paragraph{Single-pass and agent writers.}
With GPT-5.5 as the single-pass writer, the prompt has a median of 34k tokens and reaches 72k for
MMLU-Pro law. The median note has about 400 words. The agent has a budget of four counts, two draft
scores and ten turns. Algorithm~\ref{alg:episode} gives the submission rules, and
Figure~\ref{fig:agent} in Appendix~\ref{app:prompts} shows an example episode.

\paragraph{Prompt optimization budget.}
For each target, the search runs for eight rounds with up to three proposals per round. We screen
each proposal with one note per domain over 24 training domains. Candidates that improve on the
incumbent at screening are scored with two notes per domain. The writer uses fresh draws of the seed
examples, and prompts compared in the same round share the draw.

\paragraph{Program writer.}
The program writer uses the same agent loop and seed examples as the agent writer, and chooses up to
eight rules, each a question feature or a regular expression on the question or options. A logistic
regression fitted on the seed examples, with an intercept, one binary input per rule (whether the
question matches it) and an L2 penalty on the rule weights, gives the probability that the target
answers wrong; a program with no rules predicts the seed error rate. A test tool reports the fitted
program's score on the seed and hold-out examples. The submitted program predicts an error on an
evaluation question when its probability exceeds the seed error rate.

\paragraph{GRPO training.}
Each batch contains eight groups of six episodes, with one group per draw of a training domain's
seed and hold-out examples. Algorithm~\ref{alg:grpo} shows the
procedure, implemented with TRL.

\paragraph{Reward.}
The frozen predictor's log-odds (Eq.~\ref{eq:logodds}) and the soft MCC are defined in
Section~\ref{sec:writers}. The training reward in Eq.~\ref{eq:reward} compares the note with the
base-rate predictor on a fixed sample of up to 100 evaluation examples from a training domain.

\paragraph{Turn credit.}
The frozen predictor gives each tested draft a reward on the same evaluation examples as the final
note. In Eq.~\ref{eq:advantage}, the baseline $b_t$ is the group's mean final reward before any
draft, and the group's mean credit over all turns after a draft for later turns. The batch standard
deviation $\sigma_c$ is over the credits of all turns. Only agent-generated tokens receive an
advantage.

\paragraph{Objective.}
The clipped surrogate follows PPO~\citep{schulman2017ppo} and GRPO~\citep{shao2024deepseekmath},
with $\epsilon_{\mathrm{low}} = 0.2$, the clip-higher bound $\epsilon_{\mathrm{high}} = 0.28$ of
DAPO~\citep{yu2025dapo}, and no KL penalty. Each token's weight, its probability under the rollout policy divided by its probability under
the vLLM sampler that generated the episodes and capped at 3, corrects for the numerical
difference between sampler and trainer (truncated importance sampling~\citep{yao2025offpolicy}). As in DAPO, the loss is
averaged over all agent tokens of the batch rather than per episode. We use LoRA rank 16 with $\alpha = 32$ on all linear layers, a constant learning rate of $5\times10^{-5}$, four optimizer steps
per batch, sampling temperature 1, and no reasoning (thinking off) in training and evaluation. We
analyze the first 100 optimizer steps (25 batches) of each run, with a checkpoint every 20 steps. The
GPT-5.4-nano and Claude Haiku 4.5 runs were trained on eight NVIDIA H100 GPUs and the GPT-4.1 run on eight
NVIDIA H200 GPUs.

\paragraph{Choosing a checkpoint.}
We use Eq.~\ref{eq:auc} to score the checkpoints at steps 20, 40, 60 and 80 on training domains.
Step 100 ends the analyzed span, so no batches within it follow to score that checkpoint. The selected checkpoints
are at step 40 for GPT-5.4-nano, 20 for GPT-4.1 and 80 for Claude Haiku 4.5. The score needs no extra
computation, since the frozen predictor has already scored these notes, and it leaves the validation
and test domains for comparing methods; the prompt search, which has no such training signal,
compares its few candidates on validation domains instead. We use AUC rather than the reward because
the policy is optimized against soft MCC, whereas AUC does not depend on a threshold or on the
temperature, and measures whether a note helps rank the target's errors.

\paragraph{Cost.}
On the test domains, a GPT-5.5 single-pass note takes a median of 34k input and 2.6k output tokens
(1.8k of them reasoning). An agent note takes 243k input tokens over a median of seven turns (165k of
them from the prompt cache) and 4.5k output tokens, plus about 300 GPT-5.5 predictor calls for its two
draft scores. Writing and scoring the 544 test notes of the GPT-5.4-nano checkpoint for all eight
targets took 1.9 hours on eight NVIDIA H100 GPUs, including model loading, or about 1.7 GPU-minutes per note;
the Gemma 4 31B agent also calls GPT-5.5 for its draft scores.

\end{document}